\documentclass[manuscript,nonacm]{acmart}
\AtBeginDocument{%
  }
\providecommand{\correspondingauthor}{\authornote{Corresponding author.}}
\setcopyright{none}

\acmJournal{JOCCH}

\usepackage{longtable}
\usepackage{float}

\begin{document}

\title{Finish the Game: A Reassessment of  the Roman Game \textit{Ludus Latrunculorum} Using AI-Driven Simulated Play}

\author{Walter Crist}
\correspondingauthor
\orcid{0000-0002-5460-9511}
\affiliation{%
  \institution{Leiden University}
  \city{Leiden}
  \country{the Netherlands}}
\email{wcrist@asu.edu}

\author{Aloïs Rautureau}
\affiliation{%
  \institution{UCLouvain}
  \city{Louvain-la-Neuve}
  \country{Belgium}
}

\author{Éric Piette }
\affiliation{%
  \institution{UCLouvain}
  \city{Louvain-la-Neuve}
  \country{Belgium}}
\email{eric.piette@uclouvain.be }


\begin{abstract}
The ancient Roman game \textit{ludus latrunculorum} has enough rules attested in Latin texts to produce a largely playable game, but the archaeological record has yielded a considerable number of objects that fit the quadrangular description of these boards, though they have a wide range of sizes. It is not clear whether the rules would function effectively on a range of boards from 6x6 to 17x18. Previous work using artificial-intelligence driven simulated play suggested that boards over 10x10 were not likely to have been used to play \textit{ludus latrunculorum}. However, those experiments relied on pairing an agent using an aggressive strategy with one using a defensive strategy to produce completed games. This research moves beyond that strategy by using equally matched hybrid agents that combine Monte Carlo tree search with alpha-beta search. We also tested whether two ethnographically documented mechanisms, blocking wins and chain captures, could increase game completion rates and reduce game length. Across the six board sizes larger than $10 \times 10$, completion rates with slide movement and no chain captures were $54\%$ under the base rules and $98\%$ when blocking wins were allowed. This finding challenges our previous interpretation of the archaeological evidence. While the results do not provide a definitive answer as to how the game was played, we present three possible interpretations of the archaeological evidence for \textit{ludus latrunculorum}. More broadly, this study highlights the importance of assessing how sensitive archaeological interpretations derived from AI-driven simulations are to assumptions about game rules and the behavior of artificial agents.
\end{abstract}

\ccsdesc[500]{Applied computing~Archaeology}
\ccsdesc[300]{Applied computing~Anthropology}
\ccsdesc[300]{Applied computing~Arts and humanities}
\ccsdesc[500]{Computing methodologies~Game tree search}
\ccsdesc[500]{Computing methodologies~Agent / discrete models}

\keywords{Board Games, Archaeology, Roman Empire, Ludus Latrunculorum}


\maketitle

\section{Introduction}
Since the 1990s, archaeological games research has undergone a renaissance. As the evidence for games played by past societies reached a critical mass and researchers became interested in revisiting long-held assumptions about this class of materials that remained comparatively ignored for decades, the archaeological record has shown that gaming was an important part of ancient life and is not as invisible as was once thought. Our understanding of the social effects of play continues to grow as researchers examine the archaeological contexts in which evidence of games is found \cite{DeVoogtEerkensDunnVaturi2013, CristEtAl2016, PaceEtAl2024}. Increasingly, archaeologists are becoming aware that gaming objects are a part of the archaeological record, and can provide important interpretations about the past that may not be available through analysis of other artifact classes \cite{DeVoogtEtAl2020}. Nevertheless, the full extent of the ways that people engaged in play in the past remains understudied \cite{PolitopoulosEtAl2023}. In particular, specifics about ancient gameplay are elusive, yet emerging technologies have enabled the development of computational methods that allow us to explore the nuances of gameplay in the ancient world in more detail \cite{RautureauEtAl2026}.

In this vein, recent work exploring AI-driven simulations of ancient games can also help us to better understand the archaeological record of games. While this field of research is in the very early stages of development \cite{CristSoemers2023}, researchers have already combined AI-driven simulations with traditional archaeological methods to help identify previously unknown games \cite{CristEtAl2026}. These simulations have also been used to examine gameplay preferences when a game's board changes \cite{CristPietteInpress} and to playtest and critique previously reconstructed rules \cite{MastersCourts2026}. Similar research has been conducted to explore the Roman board game \textit{ludus latrunculorum} to determine whether boards of various sizes matching the description provided by Roman authors are suitable for this game \cite{CristEtAl2024}. The present study revisits this question by considering a broader range of rulesets and employing different playing agents. In particular, we examine how rule mechanisms drawn from the ethnographic record affect game length and completion rates across different board sizes. This allows us to provide a more informed and nuanced discussion of the landscape of games played during the Roman era and to continue to refine the types of AI-driven simulations that can be used to study ancient games.

\section{Rules for Ancient Games}
Many of the rules for ancient board games have been lost because people rarely wrote them down \cite{CristSoemers2023, Finkel2007}. However, this does not mean that these rules are entirely inaccessible to us. While we may never be able to establish with certainty that an ancient game was played in a particular way, inferences can be made from the constraints provided by the archaeological material. These constraints usually relate to the geometry of the game board and the types of equipment used \cite{CristSoemers2023, Crist2023}. Because archaeological interpretation more broadly relies on inferring past practices from human behavior documented in the ethnographic record \cite{Currie2016}, examining the rules of games with analogous material constraints can help us understand how ancient games may have been played. Furthermore, games themselves can be conceived of as vague phenomena \cite{Sorensen2016}. There may never have been a single way to play a particular game, since rules can vary across time and space \cite{CristEtAlInPress}. The authority to determine which rules are considered “correct” lies with player communities and may vary depending on the places and circumstances in which people play \cite{CristGasimov2026}.

Nevertheless, games are not so different from other ancient practices whose interpretation involves a considerable degree of uncertainty stemming from “incomplete, unfamiliar, indeterminate, or bewilderingly complex evidence” \cite{Gero2007}. Through a process of “critical ludification” \cite{CristInPress}, the constraints provided by the archaeological evidence are considered alongside ethnographic evidence from similar traditional games. The resulting combinations of rules and equipment can then be tested to determine whether they function reasonably in practice. This process allows us to draw on both our knowledge of games and the archaeological record to improve our understanding of particular ancient games \cite{CristEtAl2026, CristEtAl2024}.

\section{\textit{Ludus Latrunculorum}}

The game known to us from Latin texts as \textit{ludus latrunculorum} (``game of little soldiers'') is one of the best-documented ancient games with respect to its rules, in part because several Roman authors used it as a metaphor in their works. These sources and their interpretation have been discussed in detail elsewhere \cite{Austin1934, Schadler1994}. We therefore limit ourselves here to a brief summary of the rules inferred from these texts \cite{CristEtAl2024, Schadler1994}:

\begin{itemize}
  \item \textit{Quadrangular board.} The board is square or rectangular (Varro, \textit{De Lingua Latina} 10.22).
  \item \textit{Placement phase.} The board is initially empty, and players place their pieces on it as play begins (Isidore, \textit{Origines} 18.67, and the anonymous \textit{Laus Pisonis} 192--193).
  \item \textit{Orthogonal movement.} Pieces move in a straight line along a row or column (Ovid, \textit{Tristia} 2.477).
  \item \textit{Custodial capture.} A player captures an opposing piece by trapping it between two of their own pieces (Ovid, \textit{Tristia} 2.478 and \textit{Ars Amatoria} 3.358).
\end{itemize}

\begin{figure}[H]
  \centering
  \includegraphics[width=\linewidth]{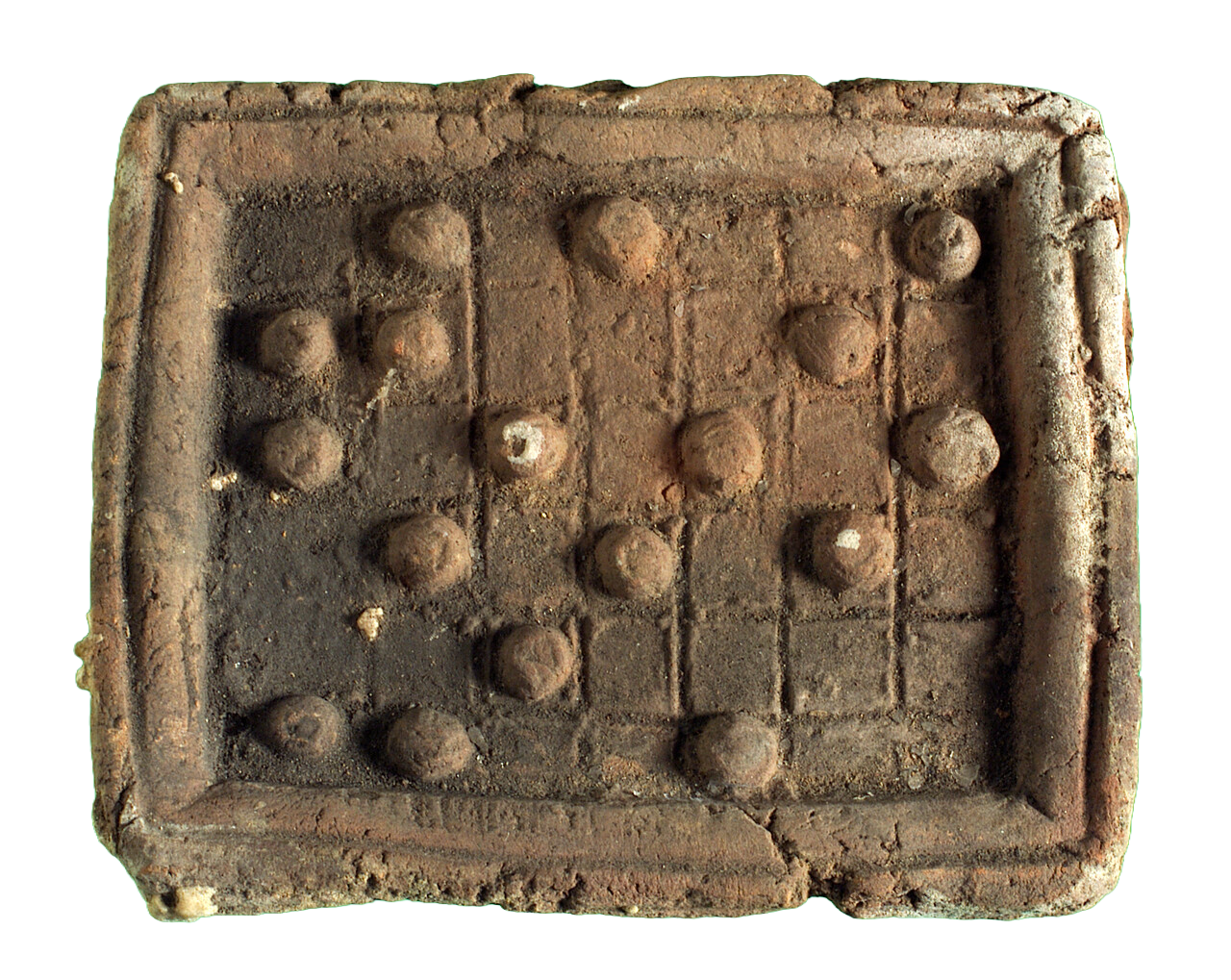}
  \caption{Terracotta model of a \textit{ludus latrunculorum} board from the Fayyum Oasis, Egypt \cite{Petrie1927}. Courtesy of The Petrie Museum of Egyptian and Sudanese Archaeology, UCL (UC59258).}
  \Description{A clay model with a grid of seven by six squares and several round pieces on it.}
\end{figure}

Many intact and fragmentary quadrangular grids identified as game boards have been found at Roman-era sites both within the Roman Empire and just beyond its borders (Tables~1 and~2). The intact grids range in size from $6 \times 6$ to $17 \times 18$ \cite{Stanekova2020}, an unusually wide range if all were used for the same game.

Previous research using AI-driven simulated play with rules consistent with the Roman sources for \textit{ludus latrunculorum} found that games on boards larger than $10 \times 10$ could last a very long time. Hundreds of turns sometimes passed without a capture, raising doubts about whether human players would have been willing to continue playing under these conditions \cite{CristEtAl2024}. The study favored slide movement over step movement, in part because games with step movement were less likely to reach a conclusion \cite{CristEtAl2024}.

The authors also considered the possibility that key rules were missing from the written record. However, the results of their AlphaBeta simulations, together with the concentration of larger boards along and beyond the frontiers of the Roman Empire, led them to favor the interpretation that these boards were used for other games \cite{CristEtAl2024}.

\subsection{Complications in Simulating \textit{Ludus Latrunculorum}}

The question remains, though, whether the rules and the specific implementation of the AlphaBeta-based playing agents used in these previous experiments were sufficient to properly assess these boards. Those experiments took a minimalist approach to the critical ludification of \textit{ludus latrunculorum}, whereby rules were taken from the ethnographically documented games \textit{kharebga} from Algeria \cite{Bellin1964} and \textit{siga} from Egypt and Sudan \cite{Davies1925, Lane1836} only when necessary to address questions left unanswered by the surviving Roman sources. These questions included how many pieces each player should use ($n/2 - 1$ on boards with an even number of squares, where $n$ is the total number of squares), how the pieces should be placed (generally two at a time), whether pieces could move one space at a time or several (both possibilities were tested), and whether captures were allowed during the placement phase (they were not).

There are, however, other rules in these ethnographically documented games that could reduce the tendency of games to stall during simulation, as well as shorten their duration. These rules were not applied in the previous experiments because the minimalist approach sought to introduce additional rules only when strictly necessary to make the game function. Davies' account of \textit{siga} \cite{Davies1925} describes a chain capture rule, whereby a piece that has just made a capture may move again if another capture is available to it. This is similar to the familiar multiple capture rule in checkers. An account of the Tunisian game \textit{kharbga}, which closely resembles \textit{siga}, also documents this rule \cite{Quemeneur1944}. Recent ethnographic research in Jordan has similarly confirmed that this rule is used in \textit{siga} there \cite{CourtsInPress}. It is therefore reasonable to model rulesets that incorporate chain captures in games that use step movement. Although Bellin's account of Algerian \textit{kharebga} does not mention chain captures inthat game which uses slide movement, we also tested this mechanism in rulesets using slide movement. This allows us to examine whether the effect of chain captures on game length and completion rates varies with the way pieces move.

Similarly, Quéméneur reports that in \textit{kharbga} a player may win by preventing their opponent from making a legal move \cite{Quemeneur1944}. This rule was also documented in Jordan, where players described wins by blocking as uncommon \cite{CourtsInPress}. This may explain why Davies did not mention the rule in his otherwise meticulous account of \textit{siga}, as he may never have encountered such a situation during play. Nevertheless, even an uncommon winning condition could affect how AI agents play a game, influencing both their efforts to block their opponent and the precautions they take to avoid being blocked themselves.

In addition to these difficulties in reconstructing the rules, there are complications in simulating games using artificial intelligence. The agents may encounter situations that are difficult for their search algorithms to resolve, leading to patterns of play that may be unrepresentative of human behavior. One example arises on large boards when opposing pieces are far apart. The agents may be unable to search far enough ahead to anticipate an interaction between the pieces. With an evaluation based solely on the number of pieces remaining on each side, a move that brings a piece closer to an opponent's piece may receive the same score as one that moves it farther away. The resulting play may appear random and continue for many turns without a capture, whereas a human player might more readily recognize the need to bring the pieces closer together. To mitigate this problem, the previous experiments used AlphaBeta search with one agent restricted to odd search depths and the other to even search depths \cite{CristEtAl2024}. With the evaluation function used in those experiments, the former was expected to play more aggressively and the latter more defensively. More games were expected to reach a conclusion with this pairing than with two equally matched AlphaBeta agents. However, human opponents do not necessarily play in this way. We therefore sought other ways to reduce the tendency of games to stall while keeping both agents' search settings identical.

\subsection{New Evidence}
\begin{figure}[H]
  \centering
  \includegraphics[width=\linewidth]{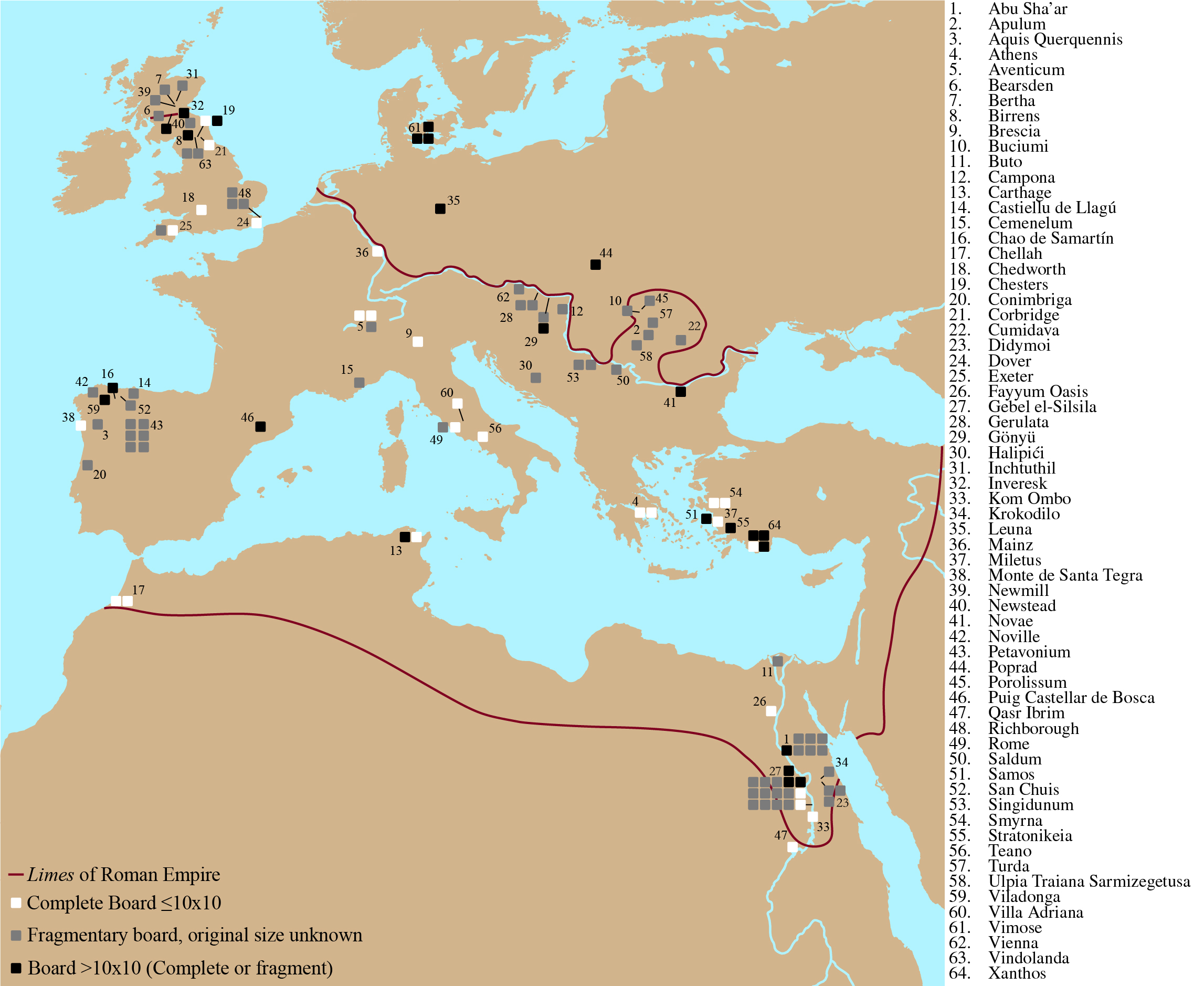}
  \caption{Map of Roman-era sites with quadrangular boards.}
  \Description{A map of the Roman Empire with sites indicating where grid boards were found}
\end{figure}

Recent discoveries and further archival research have revealed considerably more quadrangular boards that could potentially belong to \textit{ludus latrunculorum}. In particular, research in the Roman provinces of Dacia \cite{PakiCocis1993, BounegruTutila2017} and Pannonia \cite{PennKovarSebesta2025, Dobosi2026, DobosiSzabadvary2026} has significantly expanded our knowledge of Roman games in this part of central and eastern Europe, where the evidence for quadrangular boards was previously limited to a few small fragments. While twenty of these newly documented objects are fragmentary boards, several intact boards have revealed grid sizes not considered in our previous study \cite{CristEtAl2024}. These include $15 \times 15$ and $12 \times 12$ grids incised on the crepidoma of the Temple of Leto at Letoon, near Xanthus in southwestern Anatolia \cite{Talloen2024}, an $8 \times 10$ graffiti board found at the \textit{castellum} of Chellah in modern Rabat, Morocco \cite{Himich2023}, and a $7 \times 9$ graffiti board from the quarries of Gebel el-Silsila in Egypt \cite{DeVoogtNilsson2027}. A further example, previously published but overlooked in our earlier study, was found in Mainz, Germany, in the early twentieth century and presents a $9 \times 9$ grid \cite{Behrens1912}.

\begin{table}
  \caption{Intact Quadrangular Grids from Roman-era Sites}
  \label{tab:rectangular_grids}
  \begin{tabular}{lcl}
    \toprule
    Site&Size&Reference\\
    \midrule

Aventicum &	6x6	& Roman Museum of Avenches 13/15890-01\\
Athens &	6x7 &	\cite{Schadler1994}\\
Fayyum Oasis & 6x7 &\cite{Petrie1927}\\
Monte de Santa Tegra &	6x7	& \cite{FernandezPintos2017}\\
Aventicum &	6x8	& Roman Museum of Avenches X/02924\\
Qasr Ibrim	& 7x8 & \cite{Rose1996}\\
Chesters Fort &	7x8	 & \cite{Austin1934}\\
Villa Adriana & 7x8 & \cite{ManderscheidEtAl2011}\\
Corbridge &	7x8	& \cite{Murray1913Chess}\\
Gebel el-Silsila &	7x9	& \cite {DeVoogtNilsson2027}\\
Chellah	& 8x10	& \cite{Himich2023}\\
Parthenon, Athens &	8x8	& \cite{Karakitsou2009}\\
Chedworth &	8x8 & \cite{Baddesley1923}\\
Exeter &	8x8	& \cite{HolbrookBidwell1991}\\
Miletus	& 8x8	& \cite {Bell2007}\\
Smyrna	& 8x8	& \cite{ErsinErdin2015}\\
Smyrna	& 8x8	& \cite{ErsinErdin2015}\\
Brescia	& 8x8 & \cite{MoscaPuppo2012}\\
Basilica Iulia, Rome &	8x8	& \cite{Schadler1994}\\
Xanthus	& 8x8 & \cite{Bell2007}	\\
Teano &	8x8	& \cite{AgoradelSapere}\\
Kom Ombo &	8x9	& \cite{CristDunnVaturiDeVoogt2016}\\
Gebel el-Silsila	& 8x9	& \cite {DeVoogtEtAl2020}\\
Chellah	& 8x9 & \cite{Himich2023}\\
Mainz	& 9x9 &	\cite{Behrens1912}\\
Carthage &	9x10 &	\cite{DeVoogt2019}\\
Dover & 10x10 &\cite{Philip1981}\\
Xanthus	& 10x10	& \cite{Talloen2024}\\
Samos	& 11x12	& \cite{Schadler2007}\\
Puig Castellar de Biosca & 11x16	& \cite{RodrigoRequenaRomaniSala2021}\\
Xanthus	& 12x12	& \cite{Talloen2024}\\
Xanthus	& 15x15	& \cite {Talloen2024}\\
Poprad & 17x18 & \cite{Stanekova2020}\\

\end{tabular}
 \end{table}
 \begin{table*}
  \caption{Published Fragmentary Grid Boards from Roman-era sites in Europe, North Africa, and West Asia}
  \label{tab:fragmentary_boards}
  \begin{tabular}{lll||lll}
    \toprule
    Site&Max Preserved&Ref&Site & Max Preserved& Ref\\
    \midrule
Singidunum	& 2x2	& \cite{Jankovic2009Sigidunum}&Noville	& 7x6 &	\cite{PerezLosada1993}\\ 
Gerulata	& 3x2 & \cite{PennKovarSebesta2025}& Vienna	& 7x6 & \cite{Mosser2019}\\
Saldum	& 3x3 &	\cite{Jeremic2009Saldum}&Rome &	8x4 & \cite{DalMonte2024}\\
Newmill	& 3x3 &	\cite{Watkins1980}&Richborough	& 8x5 & \cite{BusheFox1928}\\
Didymoi	& 3x3 &	\cite {Brun2011depotoir}&San Chuis &	8x5 & \cite{VillaValdes20102012}\\
Porolissum	& 3x3 & \cite{PakiCocis1993}& Abu Sha’ar	& 8x6 & \cite{MulvinSidebotham2004}\\
Petavonium	& 4x1 &	\cite {CarreteroVaquero1998}&Gebel el-Silsila & 8x6 & \cite{DeVoogtNilsson2027}\\

Petavonium	& 4x2 &	\cite {CarreteroVaquero1998}&Petavonium	& 8x7 &	\cite{CarreteroVaquero1998}\\
Ulpia Traiana Sarmizegetusa	& 4x2 & \cite{PakiCocis1993}&Gebel el-Silsila & 8x7 &\cite{DeVoogtNilsson2027}\\

Cumidava &	4x3 & \cite{Gudea1971}&Abu Sha’ar	& 9x5 &	\cite{MulvinSidebotham2004}\\
Inchtuthil &	4x3 & \cite{SchadlerHall2024}&Castiellu de Llagú	& 9x5 & \cite{BerrocalRangerEtAl2002}\\
Singidunum & 4x3 &	\cite{Jankovic2009Sigidunum}&Exeter	& 9x7 &	\cite{HolbrookBidwell1991}\\
Didymoi	& 4x3 &	\cite{Brun2011depotoir}&Gebel el-Silsila & 9x7 & \cite{DeVoogtNilsson2027}\\
Bertha	& 4x4 & \cite{SchadlerHall2024}& Richborough	& 9x7	& \cite{BusheFox1928}\\
Conimbriga	& 4x4 &	\cite{DaPonte1986Conimbriga}&Petavonium	& 9x7 & \cite{CarreteroVaquero1998}\\
Halpići	& 4x4 & \cite{Busuladzic2017Bosnia}&Abu Sha’ar	& 9x8 & \cite{MulvinSidebotham2004}\\
Petavonium	& 4x4 &	\cite {CarreteroVaquero1998}&Vindolanda	& 9x7 & \cite{PennCourtsVindolanda}\\
Cemenelum	& 5x2 &	\cite{MoscaPuppo2012}&Apulum	& 9x9 & \cite{BounegruTutila2017}\\
Newstead	& 5x3 &	\cite{CatalogItHub} &Abu Sha’ar	& 10x9 & \cite{MulvinSidebotham2004}\\
Petavonium	& 5x3 &	\cite{CarreteroVaquero1998}&Gebel el-Silsila & 10x9 & \cite{DeVoogtNilsson2027}\\
Abu Sha’ar	& 5x4 & \cite{MulvinSidebotham2004}& Vimose & 11x4 & \cite{Engelhardt1869}\\
Gebel el-Silsila    & 5x4 &\cite{DeVoogtNilsson2027}&Carthage	& 11x8 & \cite{DeVoogt2019}\\
Gebel el-Silsila    & 5x4 &\cite{DeVoogtNilsson2027}&Inveresk &	11x8 &	\cite{SchadlerHall2024}\\
Gebel el-Silsila    & 5x4 &\cite{DeVoogtNilsson2027}&Gebel el-Silsila & 11x9 & \cite{DeVoogtNilsson2027}\\
Turda &	5x4 & \cite{PakiCocis1993}&Abu Sha’ar	& 11x10	& \cite{MulvinSidebotham2004}\\
Gönyű	& 5x5 & \cite{Dobosi2026}&Corbridge &	11x10 & \cite{McIntosh2024}\\
Vindolanda	& 5x5 &	\cite{PennCourtsVindolanda}&Stratonikeia	& 12x10 &	\cite{DurnagoluSogut2024}\\
Campona	& 6x3 & \cite{DobosiSzabadvary2026}&Gönyű	& 12x7 & \cite{Dobosi2026}\\
Bearsden & 6x4 & \cite{Breeze2016}&Novae	& 12x10 &	\cite{Duch2025}\\
Buto	& 6x4 & \cite{BalletEtAl2021}&Viladonga	& 12x11 &	\cite{FernandezPintos2017}\\
Aventicum	& 6x6 &	\cite{Daniaux2019}&Gebel el-Silsila & 13x8 & \cite{DeVoogtNilsson2027}\\
Buciumi	& 7x3 &	\cite{Gudea1971}& Vimose & 15x3 & \cite{Engelhardt1869}\\
Abu Sha’ar	& 7x4 &	\cite{MulvinSidebotham2004}&Birrens &	15x9 &	\cite{Robertson1975}\\
Didymoi	& 7x4&	\cite{Brun2011depotoir} &Inveravon	& 16x13 &	\cite{DunwellRalston1995}\\
Gebel el-Silsila & 7x4 & \cite{DeVoogtNilsson2027} &Chao de Samartín &	17x12 & \cite{VillaValdes2000}\\
Gebel el-Silsila & 7x5 & \cite{DeVoogtNilsson2027} & Vimose & 18x1 & \cite{Engelhardt1869}\\
Gebel el-Silsila & 7x5 & \cite{DeVoogtNilsson2027} & Leuna & 18x3 & \cite{Schulz1953}\\
Krokodilo	& 7x5 &	\cite{Matelly2011petitsobjets}\\
Gebel el-Silsila & 7x6 & \cite{DeVoogtNilsson2027}\\
Richborough	& 7x6 &	\cite{BusheFox1928}\\
Aquis Querquennis	& 7x6 &	\cite{Avelaira2015}\\
Gerulata	& 7x6 & \cite{PennKovarSebesta2025}\\
\end{tabular}
  \end{table*}

It is perhaps important to note here that the $15 \times 15$ grid from Xanthus, the $7 \times 9$ grid from Gebel el-Silsila, and the $9 \times 9$ grid from Mainz are the only known Roman-era boards in with an odd number of squares (Table~\ref{tab:rectangular_grids}). This has consequences for the implementation of rules from ethnographically documented games, because \textit{siga} \cite{Davies1925, CourtsInPress, Lane1836}, \textit{kharebga} \cite{Bellin1964}, and \textit{kharbga} \cite{Quemeneur1944} are all played on boards with an odd number of squares, usually $5 \times 5$ or $7 \times 7$, though $9 \times 9$ boards are also sometimes used. In these games, the central square is left empty during the placement phase, and pieces are placed until all other squares are filled. Boards with an even number of squares have no single central square, which complicates the application of these ethnographically documented rules to Roman-era boards.

\section{Methodology}
\subsection{Rules}
\begin{figure}[H]
  \centering
  \includegraphics[width=\linewidth]{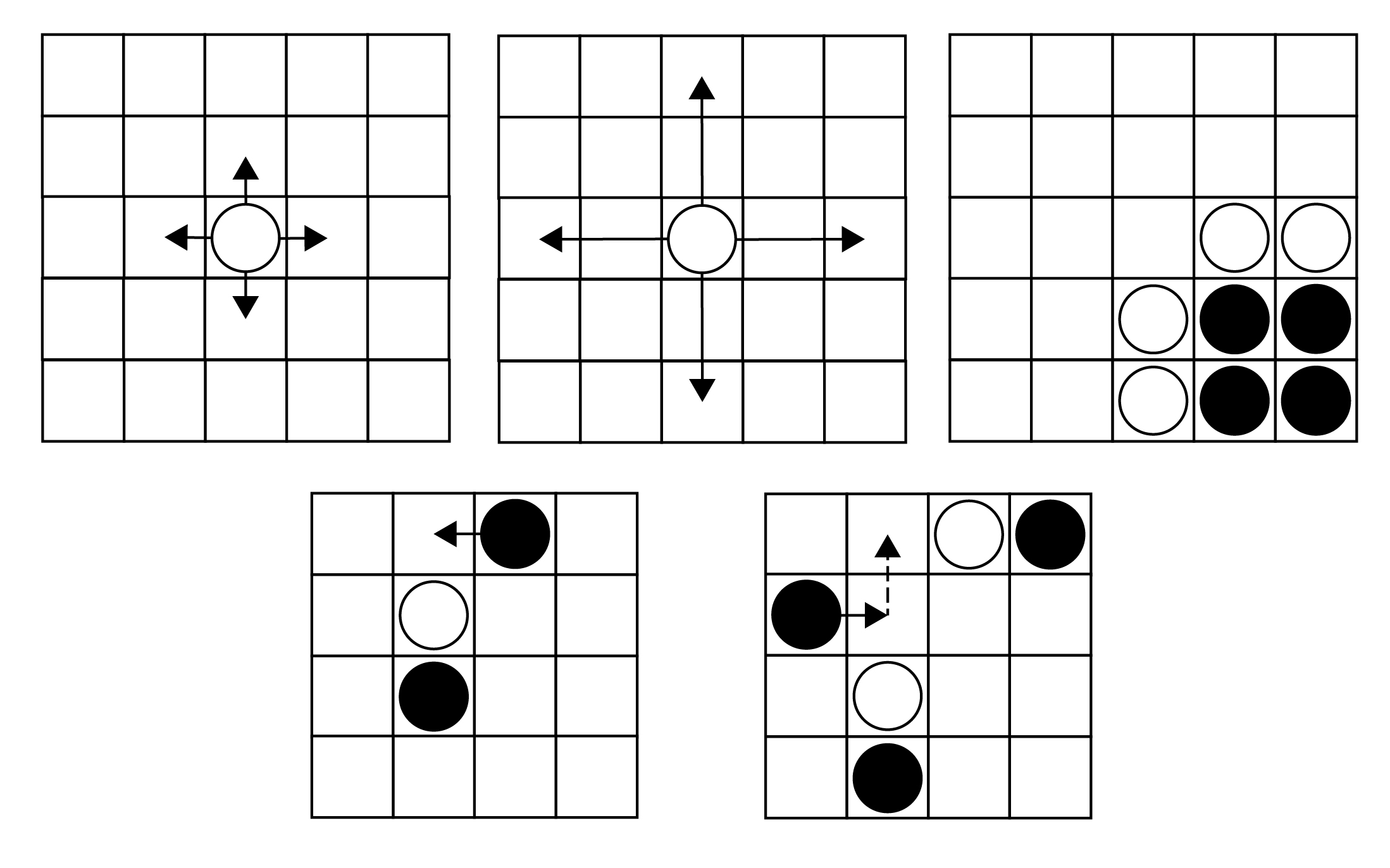}
  \caption{Rule mechanisms drawn from ethnographic evidence. Step movement (top left), slide movement (top center), blocking win (win for White, top right), custodial capture (Black captures a white piece, bottom left), and chain capture (Black captures a white piece, then moves the same piece again to capture another, bottom right).}
  \label{fig:movement}
  \Description{Five grids show a white piece moving one square or sliding several squares along a row or column, white pieces blocking all four black pieces in a corner, and a black piece making either a single capture or two consecutive captures by changing direction.}
\end{figure}

Modeling these experiments after those performed previously \cite{CristEtAl2024}, we applied rules derived from ethnographically analogous games to all of the board sizes represented on intact Roman-era quadrangular grids (Table~\ref{tab:rectangular_grids}). With respect to the game board from Poprad, we also tested a $17 \times 17$ grid because of the ambiguity of the preserved grid lines on the board itself. Aside from the size of the boards, another major difference between the ethnographic rulesets, left unresolved by the Latin sources, is whether pieces move one space at a time or any number of empty spaces in a straight line (henceforth ``step'' and ``slide'' movement, respectively). The base rulesets are the same as those used in Crist et al.'s research \cite{CristEtAl2024}. Each player starts with $\lfloor n/2 \rfloor - 1$ pieces, where $n$ is the total number of squares on the board. Players take turns placing their pieces two at a time. If a player has an odd number of pieces to place, they place a single piece on their final placement turn. Consequently, two squares remain empty after placement on boards with an even number of squares and three on boards with an odd number of squares.

No captures are made during the placement phase. Once all pieces are placed, players take turns moving one piece orthogonally. An opponent's piece is captured when a move traps it directly between two of the moving player's pieces in the same row or column (custodial capture \cite{Bell1969, Parlett1999}; sometimes also known as interception capture \cite{Murray1951}). When all of the opponent's pieces are captured, the player wins.

Our experiments also expanded the tested rulesets beyond what is explicitly reported in the Latin sources because of the considerable length of games and their tendency to stall in the previous experiments. We employed two mechanisms documented in ethnographic research:
\begin{itemize}

 \item \textbf{Blocking rule}: A player who has no legal move at the start of their turn loses the game instead of being forced to pass. This is employed in addition to the standard win condition (capture all of the opponent's pieces), not as the sole winning condition.

 \item \textbf{Chain capture rule}: A piece that has just made a capture may move again in the same turn if it makes another capture.
 \end{itemize}
 Even though the ethnographic accounts discussed above document these rules only in games with step movement, we tested them individually and in combination with both step and slide movement to assess their effects on stalling and game length. This yielded eight rulesets per board size. The various rules are illustrated in Figure~\ref{fig:movement}.

\subsection{AI Playing Agents}
To obtain game-related metrics, we use a hybrid artificial agent based on two search algorithms, minimax and Monte Carlo tree search (MCTS)~\citep[see also][]{baier2013}.

During the movement phase, the agent uses minimax search with a fixed node budget of $16{,}000$ and several classic improvements. These include alpha-beta pruning~\cite{knuth1975} (pruning branches that cannot affect the final result), iterative deepening~\cite{korf1985} (searching one ply ahead, then two, and so on), transposition tables to reuse results for positions previously encountered in the same search, and move ordering to try promising moves first (the previous best move, if any, followed by captures, then quiet moves). Direct static evaluations at the leaves of the tree are replaced with quiescence search~\cite{beal1990}. To reduce the horizon effect, the search continues through captures until it reaches a \textit{quiet} position, i.e., one in which no capturing moves are available. This stabilizes the evaluation by preventing the search from stopping in the middle of a chain of captures. To control the agent's aggressiveness, we restrict the search at the root to capturing moves if the agent is ahead by at least $\delta$ pieces and a capture is available. We set $\delta = 3$ in our experiments.

During minimax search, the agent uses a static evaluation function to determine how desirable a given game state is. This evaluation takes into account the material imbalance $p_{\mathrm{own}} - p_{\mathrm{opponent}}$, the total material left $p_{\mathrm{own}} + p_{\mathrm{opponent}}$, the number of hanging pieces $h_{\mathrm{side}}$ for each side, and each side's overall mobility $m_{\mathrm{side}}$. Here, $\mathrm{own}$ refers to the side to move. For each side, $p_{\mathrm{side}}$ counts its remaining pieces and $h_{\mathrm{side}}$ counts the opposing pieces it could capture in the current position. Mobility $m_{\mathrm{side}}$ is the number of distinct legal destination squares. A square counts only once even if several pieces can reach it. These considerations are combined for each side using
\[
  S_{\mathrm{side}} = w^h_{\mathrm{side}} h_{\mathrm{side}}
                    + w^m_{\mathrm{side}} m_{\mathrm{side}}
                    + 100 \times p_{\mathrm{side}}.
\]
The weight $w^h$ is $80$ for the side to move and $50$ for the opponent. The mobility weight $w^m$ is the same for both sides, with a value of $40$ without the blocking rule and $60$ with it. We then compute the score for the side to move as
\[
  S = \frac{S_{\mathrm{own}} - S_{\mathrm{opponent}}}
           {p_{\mathrm{own}} + p_{\mathrm{opponent}}}.
\]
This function was designed to reward progress by dividing the score difference by the total material left on the board. A fixed material advantage thus contributes more to the score as the number of pieces decreases. To further discourage stalling, the agent implements a form of ``contempt''. A position that has already occurred is scored, from the searching agent's own point of view, as a draw worth $-200$. This discourages repetition whenever the agent can find a move with a higher score. To introduce some variety in the agent's play, we add a random offset $\epsilon \sim \mathcal{N}(0, 10^2)$ with mean zero and standard deviation $10$ to the final evaluation score.

No satisfactory heuristic could be derived for the placement phase. To avoid completely random play, the agent uses the Generalized Rapid Action Value Estimation (GRAVE)~\cite{cazenave2015} variant of MCTS~\citep{coulom2006,kocsis2006}. This best-first algorithm performs a sequence of rollouts while growing a search tree in memory. GRAVE uses All Moves As First (AMAF) statistics to evaluate a move based on the outcomes of rollouts in which it was played, even when it was not the first move. When few rollouts have passed through a node, GRAVE can use AMAF statistics from an ancestor node.
Typically, rollouts continue until a terminal state is reached. We instead stop rollouts when the movement phase starts, using the same static evaluation function as minimax to score the resulting position. The GRAVE searches use $500$ iterations for each placement move and reuse the search tree across turns through node recycling~\cite{powleyMemoryBoundedMonte2017}, discounting AMAF values by a factor of $0.5$. The root usually serves as the GRAVE reference node because each search runs for $500$ iterations and a non-root node needs at least $k = 1{,}500$ visits to qualify. Other nodes can reach this threshold through tree reuse. We set the exploration constant in the UCT formula to $c = 0.01$. During rollouts, the agent selects the greedy move with probability $0.55$.

To ensure a smooth transition between the two algorithms, minimax takes over from GRAVE when $n$ individual pieces remain to be placed ($n = 5$ in our experiments).

Since \textit{ludus latrunculorum} has no known draw adjudication rule to prevent players from endlessly shuffling pieces without making progress, we classify games in our main experiments as ``stalled'' if neither player has won after $1{,}000$ plies. A ply corresponds to placing a single piece in the placement phase or making a single move in the movement phase. The limit was chosen to be roughly twice the length of exceptionally long games of chess and \textit{go}. For comparison, the chess game between Fellowes and Lali\'c at the 2024 Kingston Invitational lasted $544$ plies~\cite{McShane2024}, and the longest game in a collection of approximately $50{,}000$ professional games of \textit{go} lasted $411$ moves~\cite{SenseiLibrary}. The intuition is that human players would likely agree to stop playing before reaching this limit. A game classified as stalled may still reach a decision if play continues. We therefore also examine the effect of extending the limit to $2{,}500$ plies.

\section{Results}

The agent played $100$ games against itself for each combination of board size and ruleset (step or slide movement, with or without blocking wins and with or without chain captures). Each agent received a randomly generated seed for its own pseudorandom number generator at the start of each game. Transposition tables and search trees were cleared between games to prevent search information from being carried over from one game to the next. This resulted in a total of 13,600 simulated games across 17 board sizes and eight rulesets.

\subsection{Stalling}
\begin{figure}[H]
  \centering
  \includegraphics[width=\linewidth]{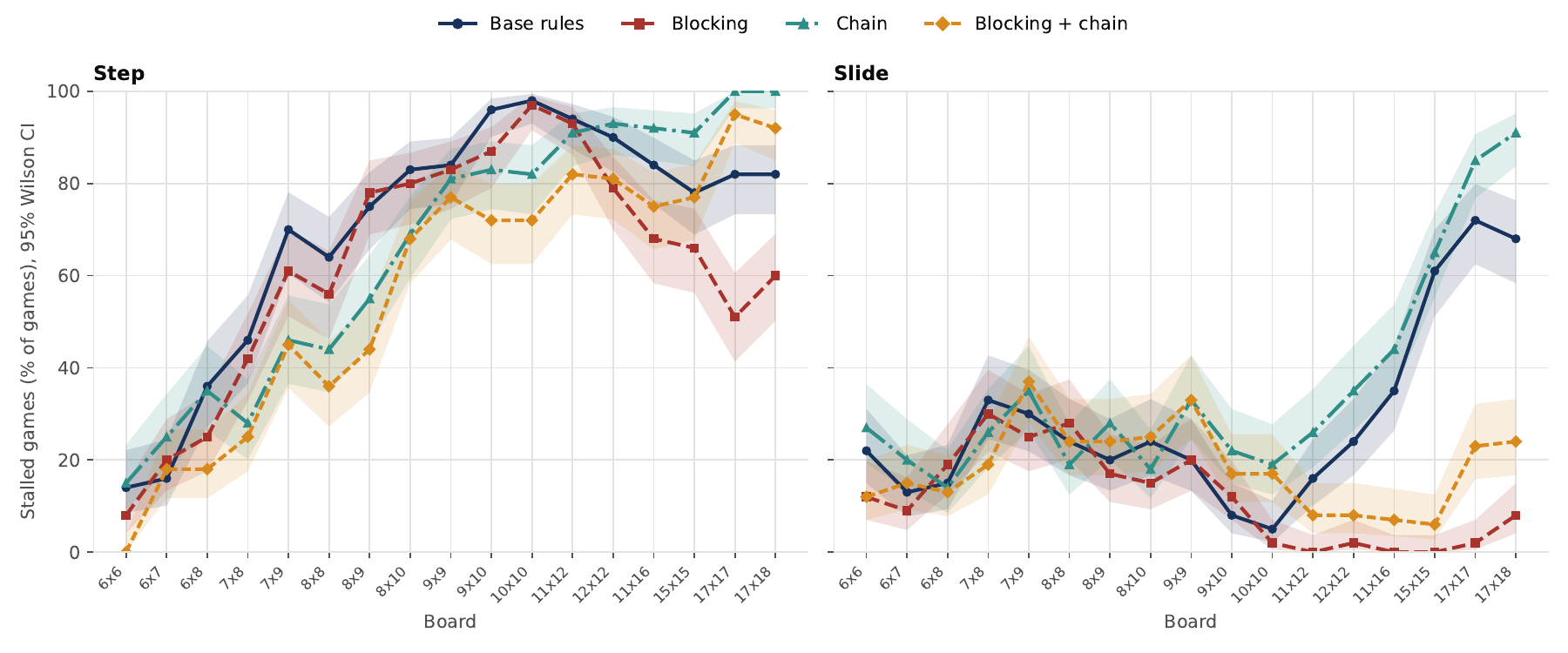}
\caption{Stall rate for each board size and ruleset at the $1{,}000$-ply limit. Shaded areas show $95\%$ Wilson confidence intervals.}
  \label{fig:stall_rate}
  \Description{Two line graphs compare stall rates across 17 board sizes. With step movement, stall rates generally rise with board size and remain high on large boards. With slide movement, stall rates rise sharply on large boards only in the two rulesets without a blocking win.}
\end{figure}

Stalled games, i.e., those in which neither agent reached a win condition within $1{,}000$ plies, were a considerable problem for several rulesets (Figure~\ref{fig:stall_rate}). This was also reported in the earlier AlphaBeta simulations \cite{CristEtAl2024}. Across the ruleset and board size combinations tested, increasing the board size usually led to a greater percentage of stalled games. This was most evident with step movement, where the stall rate generally increased up to $10 \times 10$ boards and remained high on larger boards. With slide movement, however, the pattern depended on the winning conditions. The stall rate remained relatively low across all board sizes for rulesets allowinf for a blocking win. Those without a blocking win showed a considerable increase in stall rate on boards larger than $10 \times 10$.

The effects of board size and the two additional rules were particularly evident with step movement. Under the base rules, the agents reached a win condition in more than $50\%$ of games only on the four smallest boards, with a completion rate of $54\%$ on the $7 \times 8$ board. The percentage of stalled games was generally lower when blocking wins or chain captures were allowed, particularly when both mechanisms were used. With both mechanisms, the agents reached a win condition in more than $50\%$ of games on every tested board up to and including $8 \times 9$. Under the base rules, wins were achieved in at least $75\%$ of games only on the $6 \times 6$ and $6 \times 7$ boards. With both mechanisms, the completion rates on the $6 \times 6$, $6 \times 7$, $6 \times 8$, and $7 \times 8$ boards were $100\%$, $82\%$, $82\%$, and $75\%$, respectively. The $6 \times 6$ board with both mechanisms was the only combination with step movement to produce a win in every trial.

The agents reached a win condition more often with slide movement than with step movement. Under each of the four slide rulesets, they did so in more than half of the games on every tested board up to and including $11 \times 16$. On the $11 \times 16$ board, the agents reached a win condition in $65\%$ of games under the base rules and $56\%$ with chain captures alone. On the $15 \times 15$ board, these figures fell to $39\%$ and $35\%$, respectively. Stall rates remained low on these boards when the blocking win was allowed. With blocking wins but no chain captures, fewer than $5\%$ of games stalled on each tested board from $10 \times 10$ to $17 \times 17$, with no stalls on $11 \times 12$, $11 \times 16$, or $15 \times 15$. Across the six board sizes larger than $10 \times 10$, the agents reached a win condition in $324$ of $600$ games ($54\%$) under the base slide rules and $588$ of $600$ games ($98\%$) under the slide rules with blocking wins and no chain captures. Excluding both board sizes tested for Poprad, the corresponding completion rates were $66\%$ ($264$ of $400$) and $99.5\%$ ($398$ of $400$). With slide movement, stall rates were generally higher with chain captures. This was the case on all boards larger than $8 \times 9$ when blocking wins were also allowed, and on all boards larger than $9 \times 9$ when they were not.

Across all board sizes, a smaller proportion of games ended in a win by capture when the blocking rule was in effect. This was the case for both movement types, with and without chain captures. Of the $6{,}800$ games played with a blocking win condition, $4{,}256$ ended in a win within $1{,}000$ plies. Blocking accounted for approximately $70.5\%$ of these wins (Table~\ref{tab:blocking-wins}).

In games won by blocking, the median number of pieces remaining was $4$ for the loser and $29$ for the winner. In $21.84\%$ of blocking wins, the losing player had only one piece left. In $20$ of the $6{,}800$ games in which a blocking win was possible, the first player to move was already blocked at the end of the placement phase.

To assess the sensitivity of the results to the $1{,}000$-ply limit, we continued unfinished games up to a total of $2{,}500$ plies. For this comparison, we calculated median game lengths separately for the $100$ games in each combination of board size and ruleset. We recorded unfinished games at the applicable limit of $1{,}000$ or $2{,}500$ plies. With slide movement, the overall pattern of stall rates changed little. Under the base rules with step movement, the smallest board on which the recorded median exceeded $1{,}000$ plies was $7 \times 9$ ($1{,}182$ plies). The recorded median reached the $2{,}500$-ply limit on several larger boards under the same ruleset, beginning with $9 \times 10$. For those boards, the recorded median gives only a lower bound on the number of plies needed to complete half the games.

\begin{table}[H]
\centering
\caption{Share of decisive games won by blocking (opponent left without a legal move) for each ruleset with a blocking win.
The range gives the minimum and maximum percentages across the 17 board sizes. The pooled percentage is calculated over all decisive games for that ruleset.
The last column gives the smallest number of decisive games for any one board size. Percentages based on very few decisive games can be extreme.}
\label{tab:blocking-wins}
\begin{tabular}{|l|c|c|c|}
\hline
Movement & Range over boards (\%) & Pooled (\%) & Fewest decisive games \\
\hline
Step & 50--100 & 67.8 &  3 \\
Step (chain captures) & 66--100 & 81.6 &  5 \\
Slide & 43--90  & 63.8 & 70 \\
Slide (chain captures) & 58--97  & 73.3 & 63 \\
\hline
\end{tabular}
\end{table}

\subsection{Game length}
\begin{figure}[H]
  \centering
  \includegraphics[width=\linewidth]{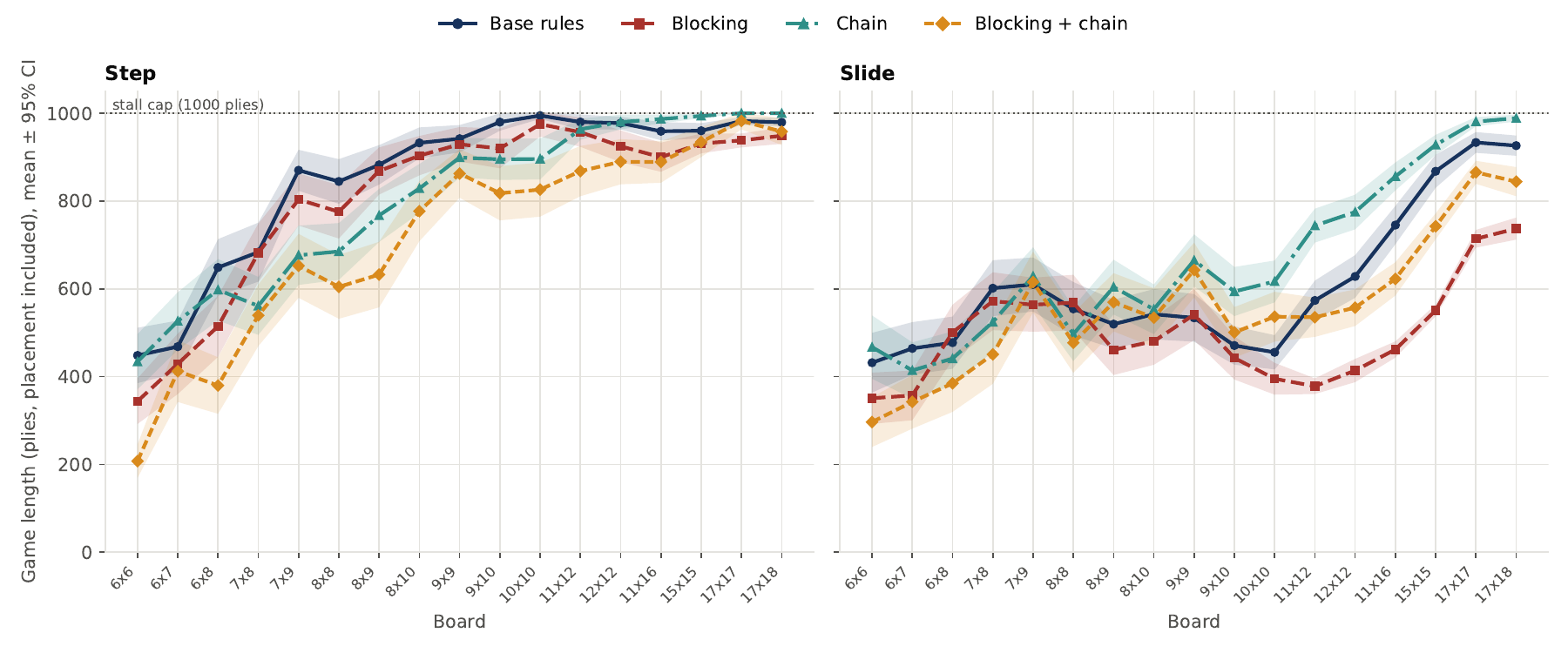}
\caption{Mean game length in plies for each board size and ruleset, including the placement phase and games that reached the ply limit. Shaded areas show approximate $95\%$ confidence intervals for the mean ($\pm 1.96$ standard errors).}
  \label{fig:game_length_any}
  \Description{Two line graphs show mean game length for step and slide movement. With step movement, the means approach the ply limit on larger boards. With slide movement, the means rise on larger boards and are lower when blocking wins are allowed.}
\end{figure}

\begin{figure}[H]
  \centering
  \includegraphics[width=\linewidth]{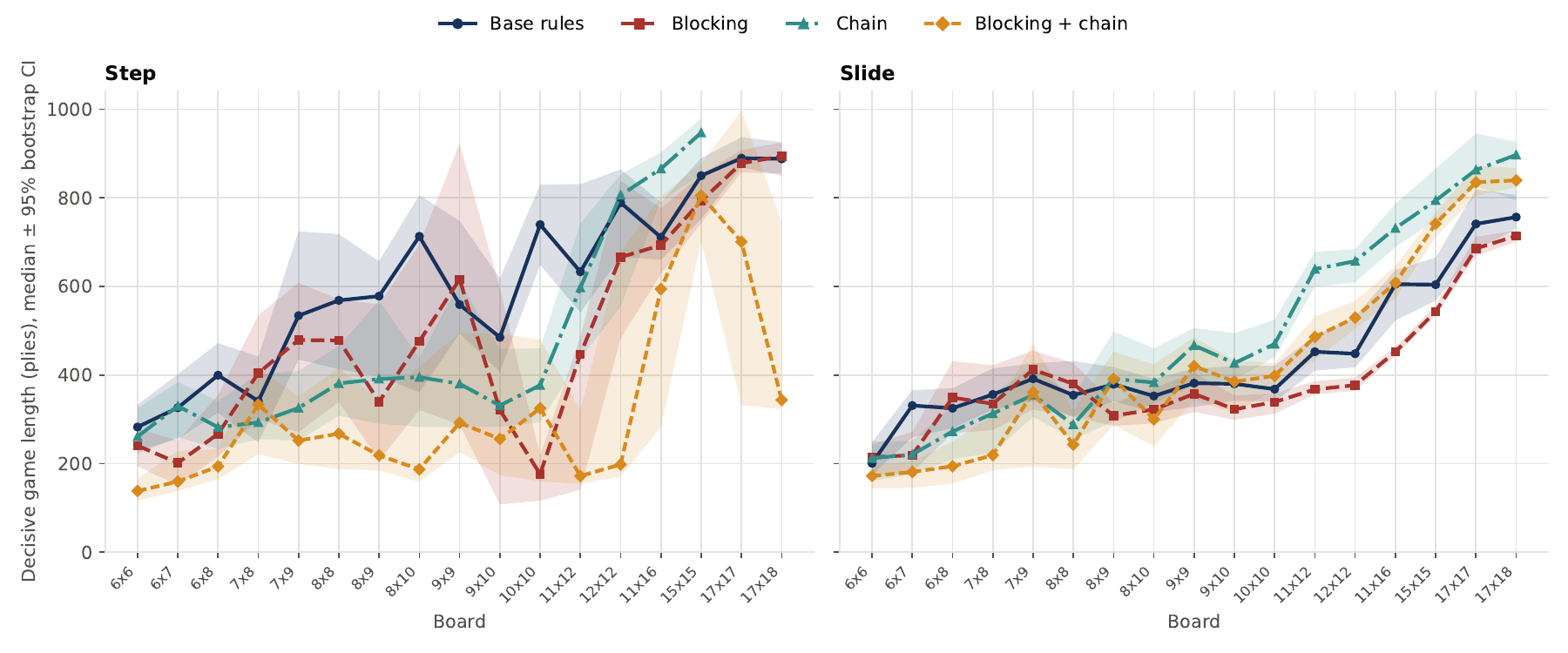}
  \caption{Median game length in plies for decisive games only, by board size and ruleset. Shaded areas show $95\%$ bootstrap confidence intervals. Medians are omitted for configurations with no decisive games.}
  \label{fig:game_length_outcome}
  \Description{Two line graphs show median game length among decisive games. The estimates fluctuate considerably with step movement. With chain captures alone and step movement, no games reached a win condition on the two largest boards. With slide movement, median game length generally increases on larger boards.}
\end{figure}

\begin{figure}[H]
  \centering
  \includegraphics[width=\linewidth]{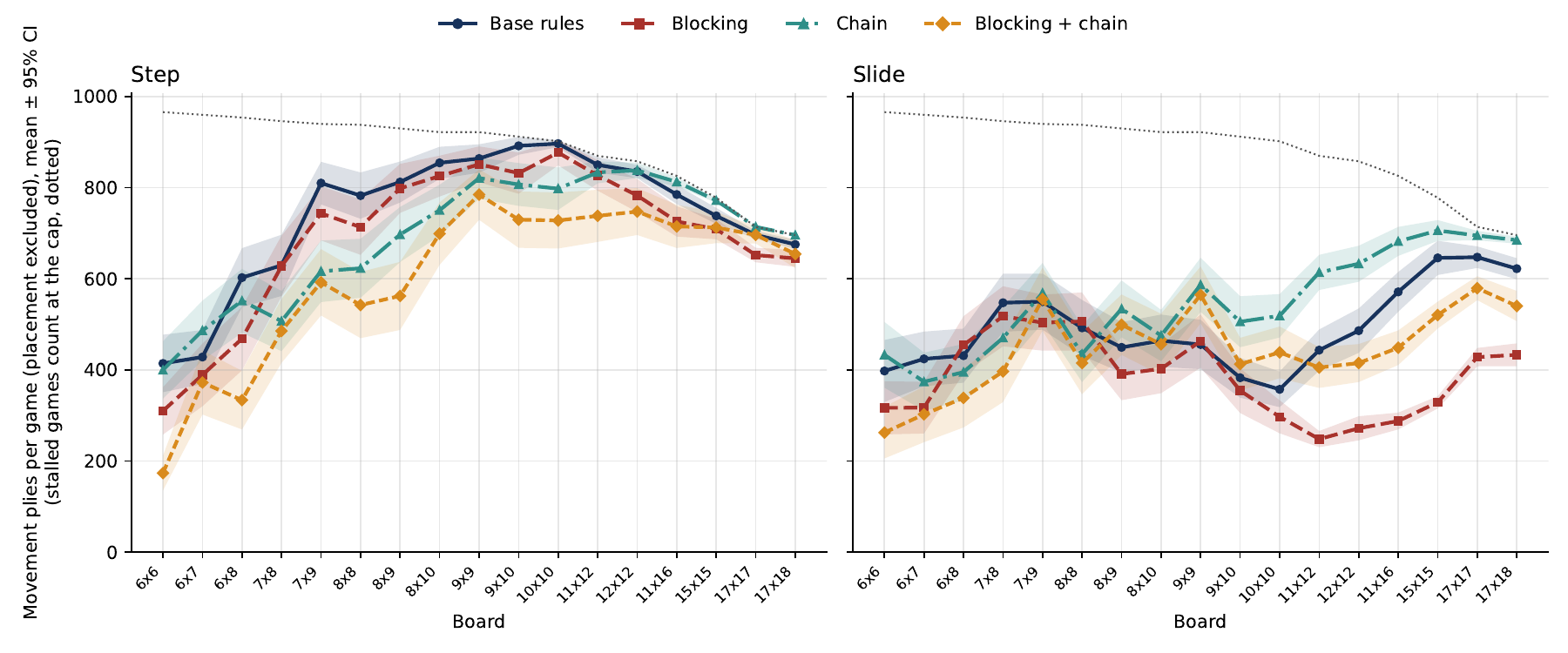}
\caption{Mean number of movement plies per game for each board size and ruleset, including stalled games. The dotted line shows the number of plies available for movement after placement. Shaded areas show approximate $95\%$ confidence intervals for the mean ($\pm 1.96$ standard errors).}
  \label{fig:game_length_movement}
  \Description{Two line graphs show mean game length excluding placement plies. With step movement, the curves decline on the largest boards as the number of plies available for movement decreases. With slide movement, the curves generally rise on larger boards.}
\end{figure}

Similarly, mean game length tended to increase with board size (Figure~\ref{fig:game_length_any}). With step movement, this was partly because a greater proportion of games reached the ply limit on larger boards. A similar trend was apparent in the median length of decisive games (Figure~\ref{fig:game_length_outcome}), though the small samples on some larger boards made the estimates less reliable for step movement. With step movement and chain captures alone, no games reached a win condition on either the $17 \times 17$ or the $17 \times 18$ board. Excluding the placement phase generally flattened the curves (Figure~\ref{fig:game_length_movement}). With step movement, the mean number of movement plies decreased on the largest boards, in part because more placements left fewer plies available for movement under the same limit.

Averaged across the 17 board sizes, games with step movement were shorter with blocking wins, chain captures, or both than under the base rules (Figure~\ref{fig:game_length_any}). The greatest reduction was observed with both mechanisms. The results for slide movement were more complex. Compared with the base rules, mean game length was lower with blocking wins alone and higher with chain captures alone. On the $11 \times 16$ board, for example, the mean was $745$ plies under the base slide rules, $462$ with blocking wins alone, and $856$ with chain captures alone. Up to $10 \times 10$, game length increased more sharply with board size for step movement. With slide movement, game length generally increased from $11 \times 12$ onwards. On all six board sizes larger than $10 \times 10$, mean game length with slide movement was lower with blocking wins, both with and without chain captures.

\section{Discussion}
While the above results do not tell us unequivocally which boards were used to play \textit{ludus latrunculorum}, they do point in some clear directions, especially when compared with the earlier AlphaBeta simulations \cite{CristEtAl2024}. The present work helps to clarify how the rules function on boards of different sizes. However, each approach has its limitations, and the results of both studies must be considered in tandem when assessing which boards might reasonably be assigned to \textit{ludus latrunculorum}. In several respects, the results of the simulations dovetail with the archaeological evidence.

The AlphaBeta simulations favored slide movement as the more likely movement mechanism for \textit{ludus latrunculorum}, as games with step movement were particularly prone to stalling and increased considerably in length with board size \cite{CristEtAl2024}. In the present experiments, games played under the base rules with step movement were even more prone to stalling on many of the smaller boards. However, stall rates were generally lower with slide movement and also decreased on most smaller boards when both blocking wins and chain captures were added to the rules with step movement, in keeping with the ethnographic evidence. With step movement and both mechanisms, wins were achieved in at least $50\%$ of games on all tested boards up to and including $8 \times 9$. The earlier AlphaBeta simulations with step movement also reached this threshold on all boards they tested up to that size. With both mechanisms, the hybrid agents reached a win condition in at least $75\%$ of games on the four smallest boards in the present experiments ($6 \times 6$, $6 \times 7$, $6 \times 8$, and $7 \times 8$), compared with the three smallest experiments using AlphaBeta \cite{CristEtAl2024}.

While the similarity of these results may suggest that the agents were playing in much the same way, it is important to recall that the AlphaBeta simulations paired an agent restricted to even search depths with one restricted to odd search depths. With the evaluation function used in those experiments, the former was expected to play more defensively and the latter more aggressively \cite{CristEtAl2024}. This pairing was intended to reduce the tendency of games to stall. In the present experiments, both agents used the same search settings. Allowing a win by blocking gave the players an additional way to win, while chain captures allowed a player to capture more than once in a turn. With both mechanisms, games with step movement frequently reached a conclusion on the smaller boards even with equally matched agents.

By comparison, the agents generally reached a win condition more often with slide movement than with step movement in the present experiments. Among the boards smaller than $10 \times 10$ tested in both studies, completion rates under the base slide rules were generally lower than in the AlphaBeta simulations. On larger boards, the results depended particularly on whether a player could win by blocking. Under the base slide rules, the lowest completion rate in the present experiments was $28\%$ on the $17 \times 17$ board (Figure~\ref{fig:stall_rate}). In the AlphaBeta simulations, only the $17 \times 18$ board had a completion rate below $75\%$ with slide movement, though only ten games were played on each of the two largest boards for this ruleset \cite{CristEtAl2024}. In the present experiments, completion rates were lower with chain captures alone than under the base slide rules on all six boards larger than $10 \times 10$. With a blocking win, however, completion rates on these boards ranged from $92\%$ to $100\%$ without chain captures and from $76\%$ to $94\%$ with chain captures. In interpreting this difference, it is worth recalling that the agents also gave greater weight to mobility when a blocking win was allowed. Although these weights were tuned for playing strength, their influence on game completion rates and game length was not independently assessed. 

One possible explanation for the higher completion rates is that the blocking rule reduces the relative safety of edge and corner squares. Pieces on an edge can only be captured along that edge, while pieces in corners cannot be captured at all. Their limited mobility, however, may make them more vulnerable to blocking. The median piece counts at the end of blocking wins suggest that, in some cases, blocking may have shortened the pursuit of the last few opposing pieces. Human players might have resigned before reaching such positions. This could partly explain the discrepancy between the frequency of blocking wins in our simulations and their reported rarity among players of \textit{siga} in Jordan \cite{CourtsInPress}.

The share of wins attributed to blocking also depends on how the end of a game is defined. If we reclassified blocking wins in which the loser had only one piece left as wins by capture, approximately $55\%$ of the same $4{,}256$ decisive games would still count as blocking wins. This estimate uses the recorded outcomes. Ending play as soon as a player is reduced to one piece during the movement phase could also influence the agents' decisions, game lengths, and completion rates. Investigating this alternative winning condition would therefore be an interesting direction for future research.

Games in the hybrid agent simulations often appeared to be shorter than in the previous experiments. Part of this difference may be due to the limit of $2{,}500$ turns in the AlphaBeta simulations \cite{CristEtAl2024}, compared with $1{,}000$ plies in our main experiments. The effect of this limit on the recorded mean depends on how often games reach it. For example, under the base slide rules on the $17 \times 17$ board, $72$ of the $100$ games reached the limit without a win. In the AlphaBeta simulations, the agents reached a win condition in $97\%$ of games on the $6 \times 6$ board with step movement and $96\%$ on the $6 \times 7$ board with slide movement, with mean durations of $800$ and $594$ turns, respectively \cite{CristEtAl2024}. In the present experiments, mean game lengths under the corresponding base rules were $448$ and $464$ plies, respectively, including placement and games that reached the limit. Counting only the movement phase of games that ended in a win gives means of $324$ and $344$ plies, respectively. Given the different limits and counting conventions, it is difficult to determine how much of the apparent reduction can be attributed to the agents themselves. Even the figures for the movement phase alone appear high in relation to estimates for human play. For example, experts in \textit{siga} estimate that the movement phase of a game on a $7 \times 7$ board takes about $50$ actions on average \cite{AljaafrehAlOudat2019}. The simulated game lengths are therefore most useful for comparing how the rules perform across board sizes and should be interpreted with caution as estimates of how long people would have played.

In the AlphaBeta simulations, games on boards larger than $10 \times 10$ were more prone to stalling than those on smaller boards. Assuming that people would generally want to play a game that could reasonably be brought to a conclusion, the low completion rates with step movement and the marked increase in game length led to questioning whether the larger boards were used for \textit{ludus latrunculorum} \cite{CristEtAl2024}. The results for step movement in the present experiments largely support this interpretation. With slide movement and a blocking win, however, the agents brought at least three games in four to a conclusion on each of the six largest boards. Whether a player could win by preventing an opponent from moving therefore has a direct bearing on how we interpret the archaeological evidence for these boards.

There are several possible interpretations of what these results tell us about the sizes of boards used to play \textit{ludus latrunculorum}. Some of these interpretations overlap, while others may contradict one another. We consider three of them below.

\subsection{Possible Interpretation 1: \textit{Ludus latrunculorum} was played with slide movement and blocking wins, and was played on all board sizes} This interpretation draws on the finding that, with slide movement and a blocking win, the agents were able to play a majority of games to completion on every board size tested. This is the simplest explanation for the results of simulated play, but it is complicated by the ethnographic and archaeological evidence. In the only ethnographic account of \textit{kharebga} in Algeria considered here, the only account of a game we have using the base rules with the slide movement, blocking an opponent does not result in a win. Instead, when a player cannot move, they pass their turn and the opponent plays again \cite{Bellin1964}. In our simulations with slide movement but no blocking rule, games stalled more often than they reached a conclusion only on the $15 \times 15$, $17 \times 17$, and $17 \times 18$ boards (Figure~\ref{fig:stall_rate}). On these boards, games were also considerably longer on average when the blocking rule was omitted (Figure~\ref{fig:game_length_any}). Most of the intact grids come from sites within the \textit{limes} of the Roman Empire, and the results suggest that a version of \textit{ludus latrunculorum} could have been played on all of them. Even the location of the $17 \times 18$ board from Poprad, Slovakia, beyond the \textit{limes}, need not preclude this possibility. Indeed, the reverse of one of the boards from Vimose bears the distinctive layout of the Roman game \textit{ludus duodecim scriptorum} \cite{Engelhardt1869}, indicating that Roman or Roman-inspired games were present as far north as Scandinavia \cite{SchadlerHall2024}.

There are nevertheless weaknesses to this interpretation. Several of these large boards are graffiti games. The $12 \times 12$ and $15 \times 15$ grids were incised on the steps of the Temple of Leto at Letoon, near Xanthus \cite{Talloen2024}. The $11 \times 16$ grid from Puig Castellar de Biosca was incised on a sandstone slab \cite{RodrigoRequenaRomaniSala2021}, and the $11 \times 12$ grid from Samos into a reused marble block \cite{Schadler2007}. Presumably, people would have played on these boards with \textit{ad hoc} pieces, perhaps stones of a suitable size collected nearby. If only the central square were left empty, as in \textit{kharebga}, a $15 \times 15$ board would require $224$ pieces distinguishable into two sets of $112$. It is perhaps improbable that players would have collected such a large number of objects to play a game. One might expect a large number of pieces for the well-made board from the princely grave at Poprad, Slovakia, but only one white piece and five dark ones were recovered from the tomb \cite{LauEtAl2022}. Large numbers of counters have occasionally been found, as at Vall{\o}by, Denmark, where $106$ came from a single burial \cite{Engelhardt1873}. Even this is less than half the number required in the $15 \times 15$ example. This suggests that either the rules tested here use too many pieces or only smaller boards were used for these rules. The finds from Leuna and Stanway may lend some support to the former possibility. At Leuna, thirty white pieces and twenty-eight dark ones were found apparently arranged on a game board that was not preserved \cite{Schulz1953, Schadler2007}. Similarly, the famous Doctor's burial at Stanway, England, contained thirteen white and thirteen blue pieces in two rows on a decayed board whose precise grid layout remains uncertain \cite{Schadler2007}. We cannot be certain, however, whether the sets of pieces deposited in these graves were complete.

\subsection{Possible Interpretation 2: There was a variant of \textit{Ludus latrunculorum} played on large boards with slide movement, and another variant on small boards with step movement.} This interpretation suggests that we may not have to choose between step and slide movement for \textit{ludus latrunculorum}. Games on large boards can certainly function with rules that fall outside those known for \textit{ludus latrunculorum}, as discussed in our previous study \cite{CristEtAl2024}. However, we have shown here that slide movement with a blocking win can also work well on large boards. Indeed, with slide movement and blocking wins but no chain captures, the agents reached a win condition in $98\%$ of games on boards larger than $10 \times 10$, compared with approximately $83\%$ on the remaining boards (Figure~\ref{fig:stall_rate}). Since traditional games are often defined vaguely, in that they do not necessarily have to have exactly the same rules to be called the same thing and, indeed, ancient games were probably played with many slightly different rulesets \cite{Crist2023, CristInPress}, \textit{ludus latrunculorum} may have used both movement types in different places and on different sizes of boards. The ethnographic record supports this, as the Tunisian game \textit{kharbga} uses the step move while the Algerian game \textit{kharebga} uses slide moves. Though neither is played on large boards, the fact that these two games essentially share the same name but use different piece movement rules shows that games are defined in a vague way, though it is unknown whether players of the game from Tunisia would recognize the Algerian game as the same, or vice versa.

\subsection{Possible Interpretation 3: \textit{Ludus latrunculorum} was played with step movement with blocking wins and chain captures, on 8x8 or smaller boards. Larger boards belong to another game for which we have no textual evidence.} With these rules, the agents reached a win condition in at least $64\%$ of games on each of the five tested board sizes with no more than eight rows and eight columns. The ratio of wins to stalls was nearly two to one on the $8 \times 8$ board and three to one on the $7 \times 8$ board (Figure~\ref{fig:stall_rate}). This broadly resembles the pattern observed on smaller boards in the AlphaBeta simulations \cite{CristEtAl2024}, though the present experiments used equally matched agents. The simulations alone do not establish this upper limit, however, as completion rates on the $7 \times 9$ and $8 \times 9$ boards were $55\%$ and $56\%$, respectively. The archaeological evidence can support this conclusion because 19 of the 33 intact boards are $8\times 8$ or smaller, and indeed the terracotta model \textit{ludus latrunculorum} boards and all of those from Italy, including Rome itself, conform to this size. These smaller-sized boards are from all corners of the empire, including Britain, Egypt, Iberia, Anatolia, Greece, Tunisia, and Morocco. Furthermore, of the 79 fragmentary boards, 51 of these are $8\times 8$ or smaller. While it is certainly possible that even the smallest preserved fragment may have once belonged to a large board, the distribution of the large fragments fits with that known for the intact ones, i.e., that they tend to be found on the fringes or outside of the empire. Since the smaller boards are those which are documented in Italy, we do not have to assume that the larger boards were known to Ovid and Varro, who would have been writing about the games that were played in Rome. Ethnographically, the step movement with blocking win and chain capture combination is commonly played in Jordan, Egypt, and Tunisia on $5\times 5$, $7\times 7$, and sometimes $9\times 9$ boards in Egypt, indicating that these rules produce games that people actually play. It also does not have the issue relating to game pieces, as several tombs have been found with a suitable number of game pieces to play on smaller boards \cite{SchadlerHall2024}.

\section{Conclusion}

Reconstructing the rules of ancient games is rarely a straightforward process. Even today, the boundaries between different games and their variants are not always clearly defined, and considerable variation can exist in the rules of a single game across different communities \cite{CristGasimov2026, CristEtAlInPress}. While Roman authors provide valuable information about the games played in antiquity, their descriptions should therefore be interpreted carefully  and not applied universally across all playing communities throughout the Empire. The presence of larger boards around its periphery could point to the existence of non-Roman games, particularly given the interactions between different populations and the presence of auxiliary troops in the Roman military. In addition, the large boards found at the Temple of Leto at Xanthus  provide evidence of their presence in a distinctly non-military context, potentially pointing to a locally-played game that may differ from \textit{ludus latrunculorum} in some way. Suggestions relating to Celtic or Nordic games as well as the Greek game \textit{polis} may provide candidates for interpreting these games \cite{CristEtAl2024}. Indeed, recent research combining use-wear analysis and AI-driven simulations has suggested the existence of blocking games in the Roman Empire \cite{CristEtAl2026}, a type of game for which Roman authors provide no known account, thereby providing evidence that games existed that were not discussed in Latin literature. This could be either because they did not know about the games played outside of cosmopolitan urban Roman society, or did not find them worth mentioning.

In our previous study of \textit{ludus latrunculorum} \cite{CristEtAl2024}, we considered two possible explanations for the difficulties encountered when simulating play on larger boards. Either important rules were missing from the surviving written accounts, or these boards were used to play other games. While the available evidence led us to favor the latter interpretation, the present results give us reason to reconsider the former. Across the six board sizes larger than $10 \times 10$, we compared two rulesets with slide movement and no chain captures. Under the base rules, $54\%$ of games ended in a win within $1{,}000$ plies, compared with $98\%$ under the ruleset that also allowed a win by blocking. This suggests that the difficulties previously encountered on these boards may have resulted, at least in part, from our assumptions regarding how the game ended. Nevertheless, the material requirements associated with playing on such boards and the limited ethnographic evidence for this particular combination of rules remain important considerations when assessing its historical plausibility.

More broadly, revisiting our own earlier conclusions illustrates the value of testing alternative assumptions in computational archaeology. Interpretations derived from AI-driven simulations can be sensitive to the rules chosen for a reconstruction, the behavior of the artificial agents, and the experimental conditions under which they play. In the present study, for example, the difficulty of completing games on larger boards persisted across all four rulesets with step movement. With slide movement, however, completion rates on these boards differed substantially between rulesets with and without a blocking win. Systematically exploring such alternatives can reveal which aspects of a reconstruction have the greatest influence on the resulting interpretations.

One particularly valuable application of these methods lies in their ability to guide further archaeological and historical research \cite{CristSoemers2023, CristEtAlInPress, CristEtAl2026, CristEtAl2024, MastersCourts2026}. In the case of the game board from Coriovallum \cite{CristEtAl2026}, the distribution of wear on the board provided independent evidence against which competing reconstructions could be evaluated. The present study illustrates how simulations can also help identify which additional evidence would be most useful in distinguishing between competing interpretations. For \textit{ludus latrunculorum}, our results suggest that distinguishing between step and slide movement is only part of the question. Evidence indicating whether a player with no legal move had to pass or lost the game could be equally informative. Identifying evidence for these aspects of play, together with the number of pieces originally used on different boards, would considerably improve our ability to determine which of the surviving quadrangular grids may have been used to play \textit{ludus latrunculorum}.

\begin{acks}
This research was supported by European Cooperation in Science and Technology (COST) Action 22145: Computational Techniques for Tabletop Games Heritage (GameTable) and a Visiting Research Fellowship from UCLouvain. We would also like to thank Summer Courts for discussions on her ethnographic work in Jordan and Tim Penn for pointing us to newly published boards.

\end{acks}

\section*{Ethics and Privacy Statement}

This research  did not involve human subjects or direct use of cultural materials, and therefore poses no ethics or privacy concerns.

\bibliographystyle{ACM-Reference-Format}
\bibliography{refs.bib}

\appendix
\end{document}